\pdfoutput=1
\documentclass[letterpaper]{article}
\usepackage{aaai2027}
\usepackage[hyphens]{url}
\usepackage{graphicx}
\usepackage{natbib}
\usepackage{caption}
\usepackage{algorithm}
\usepackage{algorithmic}
\usepackage{booktabs}
\usepackage{amsmath}
\usepackage{amssymb}
\usepackage{amsthm}
\usepackage{pdfpages}

\newtheorem{proposition}{Proposition}

\newcommand{\GITHUBUSER}{HaeSung-Oh}
\newcommand{\FigOneFile}{fig1_overview_cr6v.pdf}

\title{Rhythm Copula: Generating Inter-Beat Dependence\\in Conditional 12-Lead ECG Synthesis}
\author{Haesung Oh, Jaesung Lee\corresponding}
\affiliations{Department of Artificial Intelligence, Chung-Ang University, 84 Heukseok-ro, Dongjak-gu, Seoul 06974, Republic of Korea\\
harrydeoh@gmail.com, curseor@cau.ac.kr}

\begin{document}

\maketitle

\begin{abstract}
Conditional 12-lead electrocardiogram generation has advanced on morphology and inter-lead fidelity, yet arrhythmias defined by beat spacing, such as bigeminy, trigeminy, and frequent ectopy, are not reproduced even by generators conditioned on those labels. These rhythms are defined by a lag-selective dependence between consecutive intervals, which generators that emit intervals exchangeably, or conditionally i.i.d.\ given a recording-level latent, provably cannot produce. The bigeminy intervals generated by ten existing models are statistically indistinguishable from within-recording shuffles of the same intervals. We therefore propose the Rhythm Copula, which models the dependence between consecutive intervals under diagnostic conditioning and sets the duration of every generated beat, while a morphology backbone supplies only the recording-level scale and the beat shapes. The Rhythm Copula is a causal autoregressive density over the intervals of beats aligned to a canonical cardiac phase, so that beat duration is represented explicitly rather than distributed across the morphology. We further show that the standard train-on-synthetic score does not distinguish a correct beat order from a random one, since shuffling the beats within each synthetic recording slightly increases it ($+0.022$ for bigeminy). Across three electrocardiogram corpora, the Rhythm Copula reproduces the lag-1 interval dependence of the evaluated ectopic rhythms. In generated bigeminy waveforms, it recovers the short--long alternation and the association between the preceding interval and beat morphology. A detector trained only on its synthetic intervals transfers to annotated bigeminy in the unseen MIT-BIH database, where detectors trained on prior generators remain near chance.
\end{abstract}

\begin{links}
    \expanded{\noexpand\link{Code}{https://github.com/\GITHUBUSER/rhythm-copula}}
\end{links}

\section{Introduction}

Cardiovascular disease is the leading cause of death worldwide
\citep{roth2020global}, and the electrocardiogram (ECG) is its primary
examination. Automated interpretation needs large annotated corpora, which
privacy, labeling cost and the rarity of many conditions limit
\citep{wagner2020ptbxl,zanchi2025scoping}. Conditional generation relieves this
constraint, from adversarial single- and multi-lead synthesis
\citep{golany2020simgan,chen2022megan} to diffusion models
\citep{ho2020ddpm,song2021score} conditioned on 12-lead labels
\citep{alcaraz2023sssd}, clinical text \citep{wang2026sediff} or physiological
models \citep{yehuda2026physiopde}. Across this progress the objective has been
per-beat morphology and inter-lead fidelity, and the evaluation criterion a downstream
classifier trained on the synthetic data.

Despite these advances, one clinically central axis remains unaddressed, namely the rhythm formed between consecutive beats. Many diagnoses made from the ECG are properties not of any single beat but of the pattern in which beats are
spaced, since ventricular bigeminy alternates a premature beat with a sinus one,
trigeminy repeats that alternation on a longer period, and atrial fibrillation is
defined by irregularity in the same intervals. Conditional generators still fail to reproduce the structure that defines these rhythms, for two reasons. First, prior generators tokenize the signal on a time grid, where the information that a beat arrived early is spread across many tokens and entangled with morphology, so that a marginally trained objective attenuates the beat-to-beat dependence rather than reproducing it. Second, the standard train-on-synthetic score does not distinguish a correct beat order from a random one, so a synthetic set can obtain a high score without the rhythm that defines its label. The bigeminy intervals generated by the compared models are statistically indistinguishable from within-recording shuffles, even when the arrhythmia label is supplied.

By Sklar's theorem, the joint law of the interval sequence separates into a marginal and a copula. Sinus
tachycardia and bradycardia reside in the marginal because they shift every interval alike, whereas
bigeminy and trigeminy reside in the copula because they are defined by a
short interval followed by a long one. Under this decomposition, the
failure above has a structural explanation, since a generator that emits beats
exchangeably, or conditionally i.i.d.\ given a single per-recording latent, has
lag-invariant covariance and therefore cannot produce lag-selective dependence.
The physiology-informed generators that define the current state of the art lie
outside this result, yet the objects they inject add no coupling between
consecutive intervals, since a limit-cycle oscillator
\citep{mcsharry2003dynamical} carries no memory across cycles and a coupled
reaction--diffusion prior \citep{yehuda2026physiopde} couples the leads in space.
We therefore retain their strategy of injecting a physical object into the generator and change only the object itself, learning
the Rhythm Copula over a within-recording representation that removes the
recording-level rate while keeping the interval magnitudes that carry the
dependence.

In this paper, we introduce a conditional 12-lead ECG generator that produces the dependence between consecutive beats that defines arrhythmias such as bigeminy and trigeminy. We show that generators that are (i)~exchangeable or (ii)~conditionally i.i.d.\ given a recording-level latent have lag-invariant covariance and therefore cannot produce lag-selective dependence, which places the failure of prior methods on structural grounds. The Rhythm Copula is a causal autoregressive density over a within-recording representation that removes the recording-level scale while preserving the interval magnitudes, so that it sets the duration of every generated beat while the backbone supplies only the scale and the beat shapes. We further show that the standard train-on-synthetic score does not distinguish a correct beat order from a random one, since shuffling the beats within each synthetic recording slightly increases it ($+0.022$ for bigeminy). Across three corpora the generated lag-1 dependence matches the real value for the evaluated ectopic rhythms, and a detector trained only on our synthetic bigeminy intervals transfers to annotated bigeminy on the unseen MIT-BIH database, where detectors trained on prior generators remain near chance.

\section{Related Work}

Synthetic ECG generation relieves the scarcity of annotated recordings. Early
single-lead work coupled the generator to a simulator or embedded ordinary
differential equations for the shape of a beat
\citep{golany2020simgan,golany2021odegan,zhu2019bilstm,golany2020improving}.
Twelve-lead synthesis must respect that the leads project one electrical source,
which was addressed by a shared representation across leads
\citep{chen2022megan}, generation in vectorcardiogram space
\citep{gopal20213kg}, and a spatial lattice governed by learned partial
differential equations \citep{yehuda2026physiopde}. Diffusion and score-based
models \citep{sohldickstein2015thermo,ho2020ddpm,song2021score} became dominant,
conditioning on diagnostic labels \citep{alcaraz2023sssd} and on clinical text
and patient metadata
\citep{lai2025diffusets,lai2025ecgtwin,sang2025personalization,wang2026sediff}.

A parallel line injects cardiac physiology through a limit-cycle oscillator whose
interval sequence is supplied externally from heart-rate-variability statistics
\citep{mcsharry2003dynamical,malik1996hrv}, reaction--diffusion models of
propagation \citep{quirozjuarez2019reaction,potse2006comparison}, and learned
neural differential equations
\citep{chen2018neuralode,rackauckas2021universal,yehuda2026multiode}. Circle maps
of two competing pacemakers describe beat spacing for an individual recording
\citep{glass1991cardiac}.

Generative models of this kind operate on a learned representation of the signal.
Discrete tokenization in the vector-quantized family
\citep{oord2017vqvae,lee2023timevqvae} places tokens on a time grid, so that each
token spans a fixed window of wall-clock time and the arrival of a beat is
described jointly with its morphology. In ECG analysis it is
standard practice to detect R-peaks and align beats to a common length before
further processing \citep{afonso1999beat,makowski2021neurokit}, and recent
generators adopt the same alignment when reconstructing individual cycles
\citep{wang2026sediff}.

Separating a joint law into marginals and a dependence structure is the classical
subject of copula theory
\citep{sklar1959fonctions,joe1997multivariate,nelsen2006copulas}, long used in
econometrics and reliability analysis. Recent work parameterizes the dependence
structure with neural networks, enforcing the properties a copula must satisfy
through the architecture itself \citep{ling2020acnet} and estimating joint
predictive distributions for multivariate time series with attention
\citep{drouin2022tactis}.

\section{Method}

\begin{figure*}[t]
\centering
\includegraphics[width=0.98\textwidth]{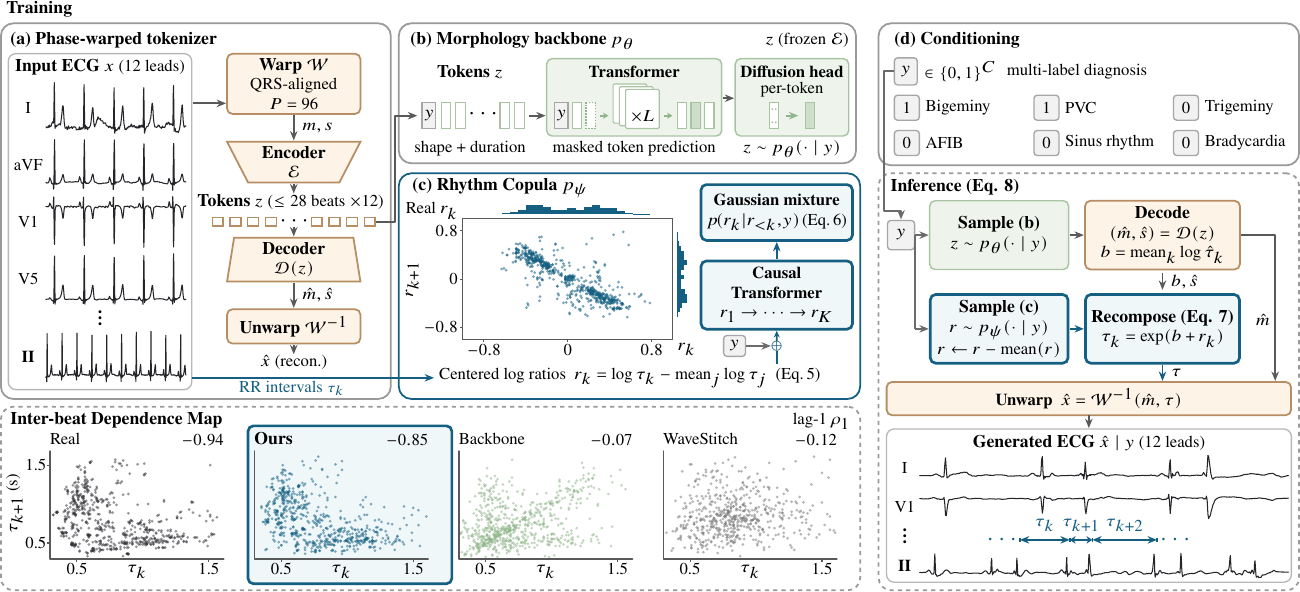}
\caption{Overview of the method. \textbf{Training.} (a)~A phase-warped tokenizer
aligns QRS complexes on a cardiac-phase grid and encodes beat shape and duration
in tokens $z$. (b)~A masked autoregressive backbone models $z$. (c)~A causal
Transformer with a Gaussian-mixture head models inter-beat dependence. The
scatter plot shows centered log-ratios $r_k$ from a real bigeminy recording
(Eq.~\eqref{eq:logratio}). Both models are conditioned on the multi-label diagnosis $y$ in (d).
\textbf{Inference.} Sample $z$, decode \mbox{$(\hat{m},\hat{s})=\mathcal{D}(z)$},
and obtain the mean log-duration $b$ over valid beats, shown as
$b=\operatorname{mean}_k\log\hat{\tau}_k$. With the sampled and centered $r_k$,
recompose $\tau_k=\exp(b+r_k)$ and unwarp (Eq.~\eqref{eq:sample}).
\textbf{Dependence map.} Each $\rho_1$ is the median of within-recording lag-1
Pearson correlations of unpadded RR intervals over the same 66 recordings
per source used for the observed values in Table~\ref{tab:isotopy}.}
\label{fig:overview}
\end{figure*}

\paragraph{Problem formulation.}
A recording is a multivariate waveform $x\in\mathbb{R}^{12\times L}$ sampled at
$f_s$, and a conditioning vector $y\in\{0,1\}^{C}$ collects the multi-label
diagnostic statements under which it is to be generated, so that the target is a
conditional generator $p(x\mid y)$. Detecting the $K{+}1$ R-peaks at sample
indices $n_0,\dots,n_K$ partitions the recording into beats whose durations are
$\tau_k=(n_k-n_{k-1})/f_s$, and warping beat $k$ onto a grid of $P$ cardiac
phases gives the phase-indexed morphology as,
\begin{equation}
m_k[p] = x\!\left(n_{k-1} + \tfrac{p}{P}(n_k-n_{k-1})\right),
\label{eq:warp}
\end{equation}
for $p=0,\dots,P-1$, so that the pair $(m,\tau)$ carries the same information as $x$ and the inverse
warp $x=\mathcal{W}^{-1}(m,\tau)$ recovers the waveform exactly up to
interpolation. A convolutional autoencoder $(\mathcal{E},\mathcal{D})$ encodes
the warped morphology and the standardized log-warp target $s$ into tokens
$z\in\mathbb{R}^{T\times c}$, with $T=K\cdot P/S$ for stride $S$. Its
decoder returns $(\hat{m},\hat{s})=\mathcal{D}(z)$, where $\hat{s}$ predicts
$s$ at each token. In these warp coordinates we write each
duration as $\tau_k=\exp(b+r_k)$, with a recording-level log-rate $b$ and a
centered pattern $r$ (Eqs.~\eqref{eq:logratio} and~\eqref{eq:render}), and adopt the modeling assumption as,
\begin{equation}
p(m, b, r \mid y) \;=\; p_\theta\big(m, b \mid y\big)\; p_\psi\big(r \mid y\big),
\label{eq:factor}
\end{equation}
which matches the sampling of Eq.~\eqref{eq:sample}, in which the backbone $p_\theta$
generates the morphology with the log-rate $b$ and warp readout, and the Rhythm
Copula $p_\psi$ the centered pattern $r$ given $y$. The assumption separates the morphology factor, which prior conditional generators already address, from the interval factor that this work targets.

\subsection{Arrhythmia as a Conditional Temporal Copula}

Let a recording be described by the sequence of $K$ successive beat durations
$\tau_1,\dots,\tau_K$, the intervals between consecutive beats, and the diagnostic label
$y$ under which the recording is to be generated, so that the quantity a
conditional generator must produce is the joint law
$p(\tau_1,\dots,\tau_K \mid y)$. By Sklar's theorem
\citep{sklar1959fonctions,nelsen2006copulas} this joint law admits a unique
decomposition into its marginals and a copula as,
\begin{equation}
\begin{aligned}[b]
&p(\tau_1,\dots,\tau_K \mid y) = {}
\Big[\textstyle\prod_{k=1}^{K} f(\tau_k \mid y)\Big] \\[2pt]
&\times\, c\big(F(\tau_1\mid y),\dots,F(\tau_K\mid y)\,\big|\,y\big),
\end{aligned}
\label{eq:sklar}
\end{equation}
and this decomposition is precisely what separates the two kinds of rhythm
abnormality a cardiologist distinguishes. Sinus tachycardia and sinus
bradycardia are conditions of the marginal $f(\cdot\mid y)$, since they shift
every interval toward shorter or longer values while leaving the relation
between consecutive beats untouched, while ventricular bigeminy and trigeminy, by
contrast, leave the average rate broadly unchanged and reside entirely in the copula $c(\cdot\mid y)$, because what defines them is that a short interval is
followed by a long one in a fixed alternating pattern. This decomposition
motivates our model of the dependence between intervals, and it explains the
failure of existing generators on this axis as a consequence of how they factorize.

\begin{proposition}[Lag-invariant covariance under exchangeable or globally latent generation]
\label{prop:impossible}
Suppose a generator produces the interval sequence either \textup{(i)}
exchangeably in $k$, or \textup{(ii)} by drawing a single per-recording latent
$Z$ and then emitting $\tau_1,\dots,\tau_K$ conditionally i.i.d.\ given $Z$.
Then $\mathrm{Cov}(\tau_k,\tau_j \mid y)$ does not depend on $|k-j|$ for
$k\neq j$, and in particular no lag-selective dependence of either sign can be
produced. Independence further requires i.i.d.\ intervals, which under
\textup{(ii)} means a law of $\tau$ given $Z$ that does not vary with $Z$.
\end{proposition}

\begin{proof}[Proof sketch]
Under \textup{(ii)}, the law of total covariance at fixed $y$ gives the covariance as,
\[
\mathrm{Cov}(\tau_k,\tau_j\mid y)
 = \mathrm{Var}\!\big(\mathbb{E}[\tau\mid Z,y]\mid y\big),
\]
for every $k\neq j$. The indices no longer appear, so the
autocovariance is flat in lag and cannot be made strongly negative at lag one
while remaining near zero elsewhere. Under \textup{(i)} exchangeability forces
the same lag-invariance directly. The full proof is given by Lemmas~2 and~3 in the Appendix.
\end{proof}

The proposition applies to generators that are exchangeable or conditionally
i.i.d.\ given $Z$, and label conditioning or a global latent alone implies neither. The physiology-informed models draw the whole signal
jointly and so lie outside it, yet the objects they inject add no coupling
between consecutive intervals. A limit-cycle oscillator of the ECGSYN family
\citep{mcsharry2003dynamical} carries no memory across cycles, and a
reaction--diffusion prior over the lead lattice couples the leads in space.
Their failure on this axis is thus not forced by the proposition but measured
directly, and the proposition identifies what is missing, which we supply with an
interval model that, unlike a limit cycle or a spatial lattice, couples each
interval to those that precede it.

\subsection{The Rhythm Copula}

The interval model must be realized on a representation in which beat timing is represented explicitly.
A tokenizer indexed by wall-clock time does not provide one, since every token
spans a fixed duration and the information that a beat arrived early is spread
across many tokens and entangled with morphology. We therefore warp each
detected beat onto a fixed grid of $P=96$ cardiac phases and downsample by a
factor of eight to twelve tokens per beat. The input allows up to $28$ beats
and has $336$ token positions after padding. The warp remains an explicit
generated quantity, with interval scale represented additively in log space.

The autoencoder is trained with a phase-domain reconstruction term, a
smooth-$L_1$ loss on the standardized log-warp targets, and a
Kullback--Leibler term, combined as,
\begin{equation}
\begin{aligned}
\mathcal{L}_{\mathrm{tok}} = {}&
\big\|m-\hat{m}\big\|^2
+ \lambda_\tau\,\operatorname{smoothL1}(s,\hat{s}) \\
&+ \beta\,\mathrm{KL}\!\big[q(z\mid m,s)\,\big\|\,\mathcal{N}(0,I)\big].
\end{aligned}
\label{eq:tok}
\end{equation}
The objective also includes a time-domain reconstruction term $\lambda_x\|x-\hat{x}\|^2$ on the unwarped output $\hat{x}=\mathcal{W}^{-1}(\hat{m},\hat{\tau})$, whose durations $\hat{\tau}$ are decoded from $\hat{s}$.
For morphology we use a masked autoregressive model in its one-dimensional form,
unmodified \citep{li2024mar}.

Modeling the dependence further calls for a representation in which the recording-level rate is removed but the arrhythmic pattern is retained. A
within-recording rank transform removes the rate but keeps only the order of the
short and long intervals and discards their magnitudes, whereas bigeminy is
defined not by a short interval followed by a merely longer one but by a markedly
premature beat followed by a compensatory pause. We therefore choose a
representation from which the model learns relative interval magnitudes
directly, removing only the recording-level scale through the within-recording
log-ratios of the durations, defined as,
\begin{equation}
r_k=\log \tau_k-\frac{1}{K}\sum_{j=1}^{K}\log \tau_j,
\label{eq:logratio}
\end{equation}
where the subtracted mean is the log-rate $b$ of that recording. The
representation is invariant to the recording-level scale, since multiplying
every interval by the same constant leaves $r$ unchanged and its per-recording
mean is zero, while it retains the full spread and shape of the intervals, so
the interval magnitudes that ranks discard are preserved. Over this
representation we place a label-conditioned causal transformer that factorizes
$p(r_1,\dots,r_K\mid y)=\prod_k p(r_k \mid r_{<k}, y)$, embedding the scalar
$r_{k-1}$ into a $192$-dimensional model width, adding a learned positional code
and a linear embedding of the multi-label diagnostic vector at every position, and
applying four encoder layers with six heads under a causal mask. The conditional
at each position is emitted as a Gaussian mixture, and the network
is trained by minimizing the negative log-likelihood, defined as,
\begin{equation}
\mathcal{L} = -\frac{1}{K}\sum_{k=1}^{K}
\log \sum_{m=1}^{M} w_m^{(k)}\,
\mathcal{N}\!\big(r_k;\, \mu_m^{(k)},\, \sigma_m^{(k)}\big).
\label{eq:nll}
\end{equation}
Eqs.~\eqref{eq:logratio}--\eqref{eq:nll} thus model a scale-removed joint law of
the intervals without marginal CDF transforms; Eq.~\eqref{eq:sklar} motivates them.

\subsection{Recomposition and Sampling}

Generation recombines the recording-level log-rate from the backbone with the
centered pattern from the Rhythm Copula, without a separately fitted marginal.
When the morphology backbone produces a recording it emits, through its warp
channel, a sequence of beat durations whose mean log-value is the target rate of that recording, and writing that log-rate as $b$ and sampling the Rhythm
Copula for a centered log-ratio sequence $r$, we recompose the durations as,
\begin{equation}
\tau_k \;=\; \exp\!\big(b + r_k\big).
\label{eq:render}
\end{equation}
Samples are recentered over the actual beats so that the $r_k$ sum to zero, and
Eq.~\eqref{eq:render} therefore sets the geometric-mean RR interval to $\exp(b)$,
the value the backbone produced, rather than the heart rate computed from the
arithmetic mean RR, while the pattern within the recording is the one sampled by the Rhythm Copula. Because $b$ enters only as an additive constant, the geometric-mean
RR can be set to a target value separately from the sampled pattern.

The two components are trained separately and combined only at sampling time, as
summarized in Figure~\ref{fig:overview}. The
tokenizer is fitted first and then frozen, and the morphology backbone is trained
on its latents. The Rhythm Copula is trained on the log-ratios of
Eq.~\eqref{eq:logratio}, computed not from the tokenizer's warp readout but from
the R-peak intervals measured directly on the training waveforms, so that the
dependence it learns is the one present in the signal rather than the smoother
version the tokenizer reconstructs, and rare rhythm labels are oversampled so that the
alternating classes are represented in each batch. Sampling then proceeds in four steps as,
\begin{equation}
\begin{aligned}
z &\sim p_\theta(\cdot \mid y), &
(\hat{m},\hat{s}) &= \mathcal{D}(z), \\
r &\sim p_\psi(\cdot \mid y), &
\hat{x} &= \mathcal{W}^{-1}\!\big(\hat{m},\, \tau(r,\hat{s})\big),
\end{aligned}
\label{eq:sample}
\end{equation}
where $\tau(\cdot)$ is the recomposition of Eq.~\eqref{eq:render}. We
undo the log-warp standardization, exponentiate, and sum the resulting token
durations within each beat to obtain the backbone estimates $\hat{\tau}_k$.
The log-rate $b$ is the mean of $\log\hat{\tau}_k$ over the valid prefix.
We distribute each recomposed duration across its twelve tokens in proportion
to their backbone readouts in duration space. The Rhythm Copula sets the
duration of each beat and the backbone supplies its intra-beat warp profile.
The Rhythm Copula adds four percent to the parameter count and under one percent
to sampling time.

\section{Experimental Setup}
\begin{table}[t]
\centering
\small
\setlength{\tabcolsep}{5pt}
\begin{tabular}{lcc}
\toprule
Model & TSTR macro-AUC & Bigeminy RR lag-1 \\
\midrule
Real recordings & $0.9343$ & $-0.803$ \\
\midrule
\textbf{Ours} & $0.9073$ & $\mathbf{-0.723}$ \\
Backbone & $0.9052$ & $-0.062$ \\
\midrule
WaveStitch & $0.8355$ & $-0.080$ \\
VerbalTS & $0.7527$ & $-0.091$ \\
TEdit & $0.7104$ & $-0.020$ \\
TimeVQVAE & $0.6109$ & $-0.020$ \\
SSSD-ECG & $0.7887$ & $-0.115$ \\
DCGAN & $0.5427$ & $-0.063$ \\
MultiODE-GAN & $0.5058$ & $-0.023$ \\
WaveGAN & $0.4766$ & $0.000$ \\
Bridge & $0.4817$ & $+0.095$ \\
\bottomrule
\end{tabular}
\caption{Diagnostic accuracy and bigeminy rhythm fidelity on PTB-XL. Train-on-synthetic (TSTR) macro-AUC is averaged over three seeds, and the real-recordings row trains the classifier on real data. Bigeminy RR lag-1 is the mean across recordings of the within-recording lag-1 Pearson autocorrelation of RR intervals detected from the waveforms.}
\label{tab:tstr}
\end{table}

\begin{table}[t]
\centering
\small
\setlength{\tabcolsep}{4pt}
\begin{tabular}{lccc}
\toprule
Source & Observed & Shuffle null & $p$ \\
\midrule
Real bigeminy & $-0.942$ & $-0.096$ & $1.3\mathrm{e}{-35}$ \\
\textbf{Ours} & $\mathbf{-0.845}$ & $-0.110$ & $1.1\mathrm{e}{-32}$ \\
\midrule
Backbone & $-0.066$ & $-0.121$ & $0.77$ \\
WaveStitch & $-0.117$ & $-0.095$ & $0.66$ \\
VerbalTS & $-0.133$ & $-0.143$ & $0.76$ \\
TEdit & $-0.095$ & $-0.076$ & $0.92$ \\
TimeVQVAE & $-0.019$ & $-0.128$ & $0.99$ \\
SSSD-ECG & $-0.087$ & $-0.129$ & $0.57$ \\
DCGAN & $-0.066$ & $-0.085$ & $0.78$ \\
MultiODE-GAN & $-0.024$ & $-0.086$ & $0.97$ \\
WaveGAN & $-0.041$ & $-0.082$ & $0.96$ \\
Bridge & $+0.091$ & $-0.093$ & $1.00$ \\
\bottomrule
\end{tabular}
\caption{Lag-1 autocorrelation of RR intervals in PTB-XL bigeminy recordings, observed and under the shuffle null. Observed values are medians of within-recording autocorrelations. The real reference uses $66$ training recordings, with
the observed median recomputed from unpadded intervals. Shuffle values and
one-sided Mann--Whitney $p$-values are from the original analysis.}
\label{tab:isotopy}
\end{table}

Experiments use three public 12-lead corpora for training and evaluation, with a fourth held out.
PTB-XL \citep{wagner2020ptbxl} provides $21{,}799$ recordings with $71$ Standard Communications Protocol (SCP) labels
and carries rare periodic ectopy ($82$ bigeminy, $20$ trigeminy, counted whenever the SCP statement is present regardless of its likelihood),
PhysioNet/CinC~2020 \citep{alday2020cinc,goldberger2000physionet} adds $16{,}015$
recordings with $24$ labels and sporadic ectopy, and MIMIC-IV-ECG
\citep{gow2023mimicivecg} adds $783{,}676$ recordings with $34$ labels. PTB-XL
uses folds 1--8, 9 and 10 for training, validation and test, MIMIC is split so
that no patient crosses a split, and CinC, which carries no patient identifier,
uses recording-level stratified folds. MIT-BIH \citep{moody2001mitbih}, never seen
in training, is a transfer test through its beat-level bigeminy annotations. All
signals are used at $100$\,Hz over $10$\,s in one standardized voltage space,
normalized with training statistics, that preserves the Einthoven inter-lead
identity.

\paragraph{Beat sequences.} $K=28$ is a cap rather than a target: recordings with
fewer beats are padded and masked, with no repetition or concatenation, and only
$2$ of $17{,}392$ usable PTB-XL training recordings reach it. The detected
durations enter the tokenizer through the phase warp of Eq.~\eqref{eq:warp} and
supervise the tokenizer's log-warp output in Eq.~\eqref{eq:tok}. Centering,
Rhythm Copula training and the waveform dependence tests use actual intervals.
For those tests, one detector \citep{makowski2021neurokit} re-detects R-peaks
on all generators' decoded waveforms.

\paragraph{Training and baselines.} The tokenizer, backbone and Rhythm Copula
are trained once per dataset with AdamW under cosine schedules, the two priors
with an exponential moving average of the weights (Appendix). We compare against
SSSD-ECG \citep{alcaraz2023sssd}, the conditional time-series models WaveStitch
\citep{shankar2025wavestitch}, VerbalTS \citep{gu2025verbalts}, TEdit
\citep{jing2024tedit}, Bridge \citep{li2025bridge} and TimeVQVAE
\citep{lee2023timevqvae}, and the GAN/ODE models DCGAN, WaveGAN and MultiODE-GAN
\citep{yehuda2026multiode}. All generators share the splits, preprocessing,
labels and evaluation; the time-series baselines use their released settings,
SSSD-ECG and the GAN/ODE models are retrained on our data, and checkpoints are
selected on validation. The concurrent PhysioPDE-GAN \citep{yehuda2026physiopde}
and SE-Diff \citep{wang2026sediff} use different protocols and are compared
qualitatively.

\paragraph{Evaluation.} Diagnostic quality is the train-on-synthetic macro-AUC
of an \texttt{xresnet1d50} \citep{strodthoff2021benchmark} trained from scratch on
generated data and tested on the real held-out fold
\citep{alcaraz2023sssd,yehuda2026physiopde}. Rhythm is the within-recording
lag-$k$ autocorrelation of the interval series, with the heart-rate error, and
distributional fidelity is the Fr\'echet distance, the
precision--recall--density--coverage family \citep{heusel2017fid,naeem2020prdc}
and one-nearest-neighbor accuracy in a pretrained ECG-foundation embedding
\citep{li2025ecgfounder}. Each generated corpus is drawn once and held fixed.
Train-on-synthetic scores average three classifier seeds, and our model is
compared with the backbone by a five-fold paired $t$ test over the synthetic
corpus. Dependence is tested against each generator's own within-recording
shuffle null by a one-sided Mann--Whitney test, and a beat-permutation control
re-scores train-on-synthetic after shuffling beat order. Interval-only
classifiers, including the MIT-BIH detector, use a one-dimensional CNN (conv
64-64-128) on $20$ RR intervals. For MIT-BIH transfer, short synthetic inputs
are filled with the recording median, and this input also gives the synthetic
lag-1 statistic in the transfer table. MIT-BIH test windows use stride $10$
and are z-scored. We report ROC AUC and average precision, with dispersion
over twenty classifier seeds for our method and a separate bootstrap confidence
interval over test records. The MIMIC augmentation adds $1{,}000$ synthetic
positives to $50$ real ones, with within-recording interval shuffling as a control.

\begin{figure*}[t]
\centering
\includegraphics[width=0.98\textwidth]{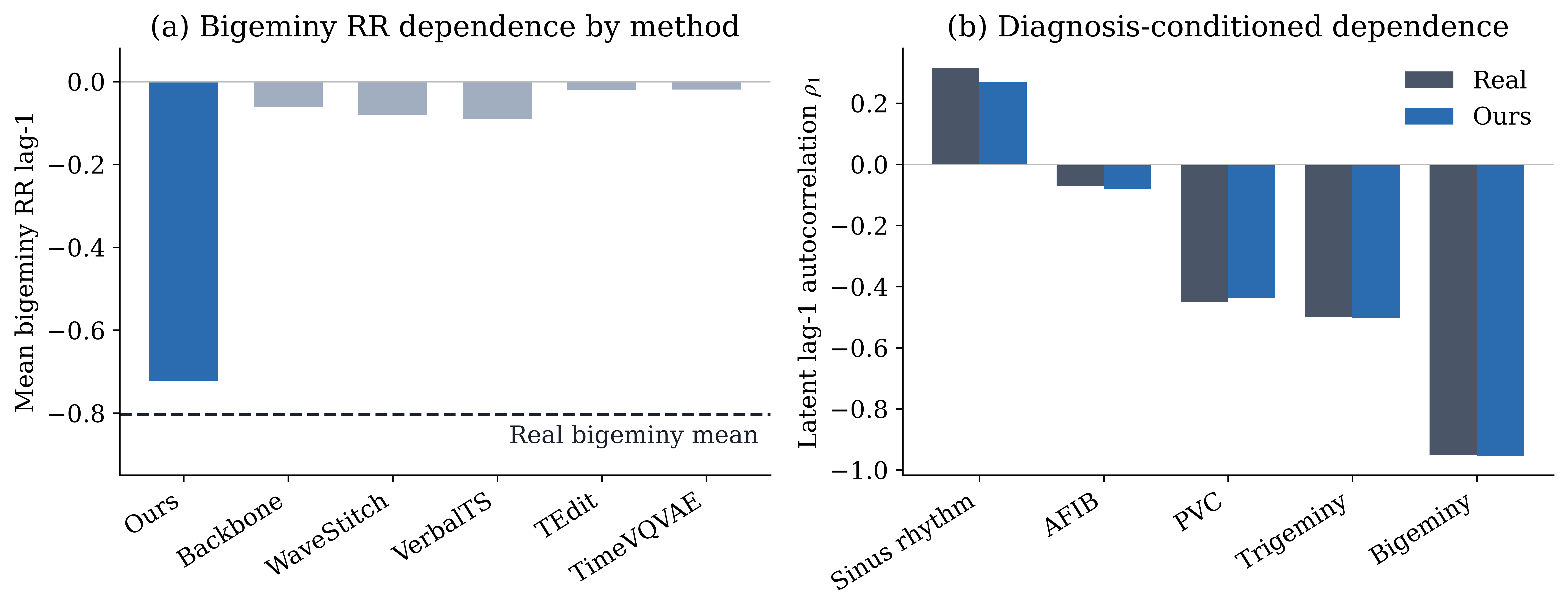}
\caption{Inter-beat dependence of generated and real recordings, measured by lag-1 autocorrelation. \textbf{(a)}~Mean within-recording lag-1
autocorrelation of waveform-derived bigeminy RR intervals for selected
generators, with the real mean marked by the dashed line.
\textbf{(b)}~Latent lag-1 autocorrelation for selected PTB-XL labels, with
generated values in blue and real values in gray.}
\label{fig:control}
\end{figure*}

\section{Results}

Table~\ref{tab:tstr} reports the train-on-synthetic macro-AUC on PTB-XL, where a
classifier is trained from scratch only on generated data and tested on the real
held-out fold, and where a classifier trained on real data reaches $0.9343$. The proposed method reaches $0.9073$ and exceeds every external generator, improving on the strongest conditional time-series baseline by about seven points. On CinC~2020 it also exceeds every external generator, reaching $0.9046$. A five-fold cross-validated paired test finds no significant difference between the proposed method and the backbone on this metric. This parity is expected because the metric does not reflect the inter-beat dependence on which the two models differ.

The sensitivity of train-on-synthetic scores to beat order is tested by
permuting beats within each synthetic recording. This removes beat order
while preserving the set of beats. In this experiment, the score increased under shuffling by $+0.022$ for bigeminy, $+0.018$ for premature ventricular
contractions and $+0.005$ for atrial fibrillation. With an interval-only
classifier, shuffling also increased the score by $+0.009$ for our model and
$+0.013$ for the backbone. The PTB-XL test fold contains eight bigeminy and
two trigeminy recordings. CinC and MIMIC have no bigeminy label.

The lag-1 autocorrelation is strongly negative for real bigeminy and near zero
for a regular rhythm, but a $28$-beat estimate fluctuates with standard deviation
near $0.19$ even under independence, so we compare each generator against its
own shuffle null.
Table~\ref{tab:isotopy} reports that real bigeminy and the Rhythm Copula show
lower lag-1 autocorrelation than their shuffle nulls ($p<10^{-22}$). None of
the ten comparison models, including the backbone, separates from its shuffle
null in this test ($p=0.57$--$1.00$). MultiODE-GAN, a physiology-informed
comparison model, has observed lag-1 $-0.024$ and a shuffle value of $-0.086$.
The concurrent PhysioPDE-GAN and SE-Diff use PDE and ODE waveform priors,
respectively. Our comparison here addresses diagnosis-conditioned dependence
between RR intervals. The proposed method's median lag-1 value is closest
to the real reference among the tested generators. Figure~\ref{fig:control}a
shows the corresponding mean lag-1 values for selected generators.

\begin{table}[t]
\centering
\small
\setlength{\tabcolsep}{3pt}
\begin{tabular}{lccc}
\toprule
Detector trained on & Synth.\ lag-1 & AUC & AP \\
\midrule
\textbf{Ours} & $\mathbf{-0.477}$ & $\mathbf{0.9985}$ & $\mathbf{0.901}$ \\
Backbone & $+0.037$ & $0.8253$ & $0.058$ \\
WaveStitch & $-0.060$ & $0.4345$ & $0.021$ \\
VerbalTS & $-0.078$ & $0.1334$ & $0.011$ \\
TEdit & $-0.065$ & $0.2856$ & $0.013$ \\
\midrule
Chance & --- & $0.500$ & $0.019$ \\
\bottomrule
\end{tabular}
\caption{Zero-shot transfer to MIT-BIH of bigeminy detectors trained on synthetic interval series. Each detector is tested on $146$ bigeminy and $7375$ normal windows, and Synth.\ lag-1 is the lag-1 autocorrelation of its synthetic training intervals. Values are averaged over twenty seeds for our method and three seeds for the other generators.}
\label{tab:mitbih}
\end{table}

\begin{table}[t]
\centering\small
\begin{tabular}{llcc}
\toprule
\raisebox{-0.5\normalbaselineskip}[0pt][0pt]{Representation} & \raisebox{-0.5\normalbaselineskip}[0pt][0pt]{Model} & Bigeminy & Trigeminy \\
 & & lag-1 & lag-3 \\
\midrule
rank transform & stationary AR & $-0.49$ & $-0.11$ \\
log-ratio & stationary AR & $-0.62$ & $-0.20$ \\
rank transform & neural & $-0.59$ & $+0.38$ \\
log-ratio & neural (ours) & $\mathbf{-0.79}$ & $\mathbf{+0.69}$ \\
\bottomrule
\end{tabular}
\caption{Ablation of the two design choices in the Rhythm Copula, read from the
autocorrelation of the generated interval sequence at each arrhythmia's own
period, with bigeminy at lag one and trigeminy at lag three.}
\label{tab:ablation}
\end{table}

\begin{table}[t]
\centering
\small
\setlength{\tabcolsep}{3pt}
\begin{tabular}{lcccc}
\toprule
Model & MAE$_{\text{HR}}\!\downarrow$ & QTc $\Delta$ & rFID$\downarrow$ & 1-NNC ($0.5$ ideal) \\
\midrule
\textbf{Ours} & $\mathbf{11.80}$ & $+8$ & $3.18$ & $0.793$ \\
Backbone & $13.20$ & $+14$ & $\mathbf{2.85}$ & $\mathbf{0.775}$ \\
\midrule
WaveStitch & $12.92$ & $+20$ & $11.60$ & $0.965$ \\
VerbalTS & $16.14$ & $-9$ & $17.42$ & $0.991$ \\
TEdit & $17.87$ & $-38$ & $22.59$ & $0.996$ \\
TimeVQVAE & $13.29$ & $+71$ & $14.46$ & $0.973$ \\
SSSD-ECG & $12.38$ & $+8$ & $13.10$ & $0.968$ \\
DCGAN & $14.93$ & $-61$ & $24.97$ & $0.997$ \\
MultiODE-GAN & $16.42$ & $-53$ & $24.96$ & $0.997$ \\
WaveGAN & $16.48$ & $-47$ & $23.16$ & $0.997$ \\
Bridge & $27.35$ & $-20$ & $16.51$ & $0.984$ \\
\bottomrule
\end{tabular}
\caption{Signal fidelity of the generated recordings on PTB-XL. Heart-rate error
is in beats per minute. The Fr\'echet distance and real-versus-synthetic
one-nearest-neighbor accuracy use an external ECG-foundation embedding.
The QTc difference is in milliseconds against a real value of $427$.}
\label{tab:neighbour}
\end{table}

Figure~\ref{fig:control}b illustrates the latent lag-1 patterns for selected
PTB-XL labels. In a separate comparison with real centered log-RR sequences,
the PTB-XL values
are $-0.448$ versus $-0.453$ for premature ventricular contraction (PVC), $-0.504$ versus $-0.501$ for trigeminy,
and $-0.936$ versus $-0.952$ for bigeminy (generated versus real).
On MIMIC, PVC gives $-0.391$ versus $-0.358$. On CinC, PVC and premature atrial contraction (PAC) give
$-0.382$ versus $-0.359$ and $-0.391$ versus $-0.364$, respectively.
MIMIC sinus bradycardia and tachycardia give $+0.010$ and $-0.013$ versus
$-0.035$ and $-0.150$. In a separate waveform analysis, generated PVC and
PAC RR lag-1 is below the corresponding within-recording shuffle null on both
CinC and MIMIC ($p<10^{-3}$).

For generated bigeminy waveforms, the Spearman correlation of preceding RR
(relative to its recording median) with beat-template deviation is $-0.32$
($-0.33$ in real recordings). Deviation is one minus the waveform correlation
with the recording template, taken as the median of beats with preceding RR
at least $0.95$ times the recording median. A short RR (less than $0.85$
times the recording median) is followed by a long RR (at least $1.15$ times
the median) in $66\%$ of cases, compared with $71\%$ for real recordings and
$35\%$ for the backbone.

The MIT-BIH detector is trained only on interval series from synthetic
bigeminy and normal recordings and evaluated on expert-annotated windows
(Table~\ref{tab:mitbih}). On MIT-BIH, the corresponding lag-1 autocorrelations
are $-0.938$ and $+0.112$. Without within-window z-scoring, the backbone and
the proposed method are indistinguishable in this test. With z-scoring, our
detector reaches ROC AUC $0.9985\pm0.0004$ over twenty seeds. In a separate
recording-level bootstrap using the mean over ten seeds, the $95\%$ confidence
interval is $[0.996,1.000]$. WaveStitch reaches $0.4345\pm0.1893$ in the
original run-level comparison (Welch $p=2.7\times10^{-14}$).
For the $146$ bigeminy and $7375$ normal windows, average precision is
$0.901\pm0.030$ for our model, $0.058$ for the backbone, and $0.021$ for the
best external generator, with a chance level of $0.019$. The reported
Pearson correlation between synthetic lag-1 and transfer ROC AUC is $-0.971$.

Table~\ref{tab:ablation} compares a within-recording rank variant and a
stationary first-order alternative with our log-ratio and neural model. The
rank variant retains negative bigeminy dependence, with lag-1 $-0.59$ versus
$-0.79$ for our model. With log-ratios, the stationary alternative gives
trigeminy lag-3 $-0.20$ versus $+0.69$ for our model. These comparisons
describe the tested substitutions. LogNormMix \citep{shchur2020intensityfree}
models inter-event times with a conditional log-normal mixture. Our mixture
acts on centered log-RR values, and our factorization combines the learned
pattern with a separately generated recording-level scale.

The proposed method is also evaluated with the metrics reported in prior work on
conditional ECG generation
\citep{alcaraz2023sssd,yehuda2026physiopde,wang2026sediff}
(Table~\ref{tab:neighbour}). On heart-rate fidelity, which is the marginal of our
decomposition, we obtain a mean absolute error of $11.80$ beats per minute at a bias of $+0.16$, whereas the baselines show systematic bias, with TEdit at $+11.2$, VerbalTS at $+5.6$ and WaveStitch at $-4.8$. On the clinical intervals, delineated with the same tool across methods, the diagnostically important QTc deviates by $+8$ milliseconds, against $-38$ and $+71$ for TEdit and TimeVQVAE and $-47$ to $-61$ for the adversarial generators. The established diagnosis-to-interval relationships are also reproduced, namely a lengthened PR interval in first-degree block, a lengthened QTc in long-QT and a widened QRS in bundle branch block, whereas every external baseline either flattens the relationship to zero or inverts its sign.
In a pretrained ECG-foundation embedding, the backbone has rFID $2.85$
and the recomposed model $3.18$. The external generators range from $11.60$
to $24.97$. The 1-NNC accuracies of $0.775$ for the backbone and $0.793$ for
our model indicate less separation from real recordings in this embedding
than for the external generators. The paired median QRS difference
(ours minus backbone) is $0$\,ms (95\% CI $[-5,0]$\,ms, $598$ recording pairs).

Synthetic data are also used to augment a MIMIC classifier that is trained on only fifty real positives and uses the interval series alone, so that any gain reflects the
inter-beat rhythm rather than the beat morphology
\citep{alcaraz2023sssd,yehuda2026physiopde}. Adding a thousand synthetic positives raises premature ventricular contraction detection from $0.65$ to $0.85$
and premature atrial contraction from $0.82$ to $0.91$. To separate the
contribution of the dependence from the increase in data, we repeat the
augmentation with the same synthetic intervals shuffled within each recording, which
preserves the interval marginals but destroys their ordering. The shuffled
augmentation reaches only $0.74$ and $0.86$, so the dependence accounts for
$+0.11$ of the ventricular gain and $+0.05$ of the atrial.

\section{Conclusion}
The Rhythm Copula models diagnosis-conditioned interval patterns on a
centered log-RR representation. The generated bigeminy waveforms show
alternating RR intervals and an association between preceding RR and beat-template
deviation. A detector trained on synthetic intervals transfers to annotated
bigeminy on MIT-BIH. The tested rank variant retains weaker bigeminy dependence,
and the stationary log-ratio alternative reverses the sign of trigeminy lag-3.
The results concern the rhythms and substitutions evaluated here. The positive
dependence of respiratory sinus arrhythmia is reproduced more weakly
($+0.07$ versus $+0.26$ in real recordings). Future work will address rhythms
with smooth modulation and longer dependence horizons.

\section*{Acknowledgments}
This work was supported by the Institute of Information \& Communications Technology Planning \& Evaluation (IITP) grant funded by the Korea government (MSIT) (No. \mbox{RS-2021-II211341}, AI Graduate School Support Program, Chung-Ang University) and by the Institute of Information \& Communications Technology Planning \& Evaluation (IITP) grant funded by the Korea government (MSIT) (No. \mbox{RS-2026-25546026}; Leading Generative AI Human Resources Development).

\bibliography{refs}



\section*{Supplementary material}

# Appendix
# Rhythm Copula: Generating Inter-Beat Dependence in Conditional 12-Lead ECG Synthesis


**Haesung Oh, Jaesung Lee**[*]

Department of Artificial Intelligence, Chung-Ang University, 84 Heukseok-ro, Dongjak-gu, Seoul 06974, Republic of Korea
harrydeoh@gmail.com, curseor@cau.ac.kr


Throughout the paper the inter-beat dependence of a recording is measured by the within-recording lag-$\ell$ autocorrelation of its interval sequence $\tau_1, \ldots, \tau_K$, the $K$ beat-to-beat intervals of that recording,

$$\rho_\ell = \frac{\sum_{k=1}^{K-\ell} (\tau_k - \bar{\tau})(\tau_{k+\ell} - \bar{\tau})}{\sum_{k=1}^{K} (\tau_k - \bar{\tau})^2}, \tag{1}$$

where $\bar{\tau}$ is the mean interval of that recording.

## Proof of the Proposition

**Proposition 1** (Lag-invariant covariance under exchangeable or globally latent generation)**.** *Suppose a generator produces the interval sequence either* (i) *exchangeably in $k$, or* (ii) *by drawing a single per-recording latent $Z$ and then emitting $\tau_1, \ldots, \tau_K$ conditionally i.i.d. given $Z$. Then $\mathrm{Cov}(\tau_k, \tau_j \mid y)$ does not depend on $|k - j|$ for $k \neq j$, and in particular no lag-selective dependence of either sign can be produced. Independence further requires i.i.d. intervals, which under* (ii) *means a law of $\tau$ given $Z$ that does not vary with $Z$.*

Throughout we fix a diagnostic label $y$ and suppress it from the notation, writing $\mathbb{E}[\cdot]$ for $\mathbb{E}[\cdot \mid y]$. We assume the generated intervals have finite second moments and are non-degenerate, $0 < \mathrm{Var}(\tau_k) < \infty$, so that every covariance below exists and the autocorrelations are well defined. Write

$$\gamma(\ell) = \mathrm{Cov}(\tau_k, \tau_{k+\ell}), \qquad \rho_\ell = \gamma(\ell)/\gamma(0), \tag{2}$$

for the autocovariance and autocorrelation of the interval sequence, where $\rho_\ell$ is the population quantity that (1) estimates.

**Lemma 1.** *If $\tau_1, \ldots, \tau_K$ are conditionally i.i.d. given a single latent $z$, then $(\tau_1, \ldots, \tau_K)$ is exchangeable.*

*Proof.* Let $\pi$ be a permutation of $\{1, \ldots, K\}$ and let $F(\cdot \mid z)$ denote the common conditional law. Conditional independence gives, for all Borel sets $A_1, \ldots, A_K$,

$$\Pr\big(\tau_{\pi(1)} \in A_1, \ldots, \tau_{\pi(K)} \in A_K\big) = \mathbb{E}_z\left[\prod_{k=1}^{K} F(A_k \mid z)\right], \tag{3}$$

and the right-hand side is unchanged if $\pi$ is replaced by the identity, because the product does not depend on the order of its factors. Hence the joint law is permutation invariant. $\square$

Consequently it suffices to prove the lag-invariance under (i). Hypothesis (ii) then inherits it and, as shown below, satisfies a strictly sharper bound.

**Lemma 2** (Lag-invariance and the exchangeable floor)**.** *Let $(\tau_1, \ldots, \tau_K)$ be exchangeable. Then*

*(a) $\mathrm{Cov}(\tau_k, \tau_j)$ takes one common value $c$ for every pair $k \neq j$. In particular $\gamma(\ell) = c$ for all $\ell \neq 0$, so the autocovariance is flat in the lag.*

*(b) $\rho_\ell \geq -\dfrac{1}{K-1}$ for every $\ell \neq 0$, and the bound is attained.*

*Proof.* (a) Fix two index pairs $k \neq j$ and $k' \neq j'$. There is a permutation $\pi$ of $\{1, \ldots, K\}$ with $\pi(k) = k'$ and $\pi(j) = j'$. Exchangeability gives the equality in distribution $(\tau_k, \tau_j) \stackrel{d}{=} (\tau_{k'}, \tau_{j'})$, and covariance is a functional of the bivariate law, so $\mathrm{Cov}(\tau_k, \tau_j) = \mathrm{Cov}(\tau_{k'}, \tau_{j'})$. Denote this common value by $c$. Exchangeability likewise makes the marginals identical, so $\mathrm{Var}(\tau_k) = \gamma(0)$ for every $k$, and (2) depends on $\ell$ only through whether $\ell = 0$.

(b) Consider the variance of the sum $S = \sum_{k=1}^{K} \tau_k$. Using (a),

$$\begin{aligned} 0 \leq \mathrm{Var}(S) &= \sum_k \mathrm{Var}(\tau_k) + \sum_{k \neq j} \mathrm{Cov}(\tau_k, \tau_j) \\ &= K\,\gamma(0) + K(K-1)\,c. \end{aligned} \tag{4}$$

Dividing by $K\,\gamma(0) > 0$ and rearranging yields $c/\gamma(0) \geq -1/(K-1)$, which is the claim since $\rho_\ell = c/\gamma(0)$ for $\ell \neq 0$ by (a). The bound is attained by any exchangeable sequence with $S$ almost surely constant, for instance $\tau_k = a + \xi_k - \bar{\xi}$ with $\xi_1, \ldots, \xi_K$ i.i.d. and $a$ constant, for which $\mathrm{Var}(S) = 0$ and hence $\rho_\ell = -1/(K-1)$ exactly. $\square$

**Lemma 3** (Global latents force non-negative dependence)**.** *Suppose $z$ is drawn once per recording and $\tau_1, \ldots, \tau_K$ are conditionally i.i.d. given $z$. Write $\mu(z) = \mathbb{E}[\tau \mid z]$. Then for*


[*]Corresponding author.

*every* $\ell \neq 0$,

$$
\begin{aligned}
\gamma(\ell) &= \mathrm{Var}_z\big(\mu(z)\big), \\
\rho_\ell &= \frac{\mathrm{Var}_z\big(\mu(z)\big)}{\mathbb{E}_z\big[\mathrm{Var}(\tau \mid z)\big] + \mathrm{Var}_z\big(\mu(z)\big)} \geq 0.
\end{aligned} \tag{5}
$$

*Proof.* Let $k \neq j$. Conditioning on $z$ and using conditional independence,

$$
\mathbb{E}[\tau_k \tau_j] = \mathbb{E}_z\big[\mathbb{E}[\tau_k \mid z]\,\mathbb{E}[\tau_j \mid z]\big] = \mathbb{E}_z\big[\mu(z)^2\big], \tag{6}
$$

while $\mathbb{E}[\tau_k] = \mathbb{E}_z[\mu(z)]$ for every $k$. Subtracting,

$$
\begin{aligned}
\gamma(\ell) = \mathrm{Cov}(\tau_k, \tau_j) &= \mathbb{E}_z\big[\mu(z)^2\big] - \big(\mathbb{E}_z[\mu(z)]\big)^2 \\
&= \mathrm{Var}_z\big(\mu(z)\big),
\end{aligned} \tag{7}
$$

an expression in which the indices $k$ and $j$ no longer appear. The law of total variance gives $\gamma(0) = \mathrm{Var}(\tau_k) = \mathbb{E}_z[\mathrm{Var}(\tau \mid z)] + \mathrm{Var}_z(\mu(z))$, and dividing produces the stated ratio. Both terms in the denominator and the numerator are non-negative, so $\rho_\ell \geq 0$. □

*Proof of Proposition 1.* By Lemmas 2 and 3 the autocovariance is constant across all non-zero lags under either hypothesis, so no lag-selective dependence of either sign can be represented. A generator obeying (i) or (ii) cannot place strong negative dependence at lag one while leaving longer lags near zero, which is the signature of bigeminy, nor can it place dependence at lag three while leaving lags one and two near zero, the signature of trigeminy. □

**Remark (quantitative gap).** With the $K = 28$ beats of our representation, hypothesis (i) confines the lag-one autocorrelation to $\rho_1 \geq -1/27 \approx -0.037$, and hypothesis (ii) confines it to $\rho_1 \geq 0$. Real ventricular bigeminy in PTB-XL exhibits $\rho_1 = -0.803$, which the exchangeable floor falls short of by a factor of roughly twenty-two. Increasing capacity moves neither bound, since neither depends on the parameterisation of the generator, only on how it factorises the interval sequence.

**Remark (scope).** The result constrains generators that emit intervals exchangeably or conditionally i.i.d. given a single recording-level latent; label conditioning or a global latent alone implies neither. It does not cover generators that draw the whole signal jointly with explicit temporal structure. The Rhythm Copula factorises as $p(r_1, \ldots, r_K \mid y) = \prod_k p(r_k \mid r_{<k}, y)$ with a causal dependence on the entire prefix, and each interval is the monotone image $\tau_k = \exp(b + r_k)$ of its log-ratio, so the interval sequence carries that same dependence. Neither exchangeability nor conditional independence given a single latent applies, and the bounds above do not bind it.

## Implementation Details

**Phase-warped tokenizer.** The tokenizer is a convolutional autoencoder with a base width of 64 channels and three downsampling levels, trained for 60 epochs with AdamW at a learning rate of $10^{-3}$, weight decay $10^{-4}$, batch size 64, and a cosine learning-rate schedule spanning the full run. The objective combines the phase-domain reconstruction term $\|m - \hat{m}\|^2$, the time-domain reconstruction term, a smooth L1 warp term on standardized log-durations, and a Kullback–Leibler term weighted by $\beta$, with $\lambda_\tau = 1$ and $\beta = 10^{-5}$. The tokenizer is fitted first and then frozen, so that both priors are trained on a fixed representation.

**Backbone.** The backbone (Li et al. 2024) runs over the 336 phase tokens and trains with AdamW at a learning rate of $10^{-4}$, $\beta_{1,2} = (0.9, 0.95)$, weight decay 0.02, and gradient-norm clipping at 3.0, under a cosine schedule with a linear warm-up and an exponential moving average of the weights at decay 0.999, and the averaged weights are the ones used for sampling. The multi-label diagnostic vector $y \in \{0, 1\}^C$ enters through a linear class embedding, and sampling proceeds under a cosine masking schedule without classifier-free guidance.

**Rhythm Copula.** A learned start token occupies the first position of the causal Transformer, so that $r_1$ is predicted from the label alone. The Gaussian-mixture output uses $M = 6$ components, with log-standard-deviations clamped to $[-4, 4]$ for numerical stability. Training uses AdamW at a peak learning rate of $3 \times 10^{-4}$, $\beta_{1,2} = (0.9, 0.95)$, weight decay 0.02, gradient-norm clipping at 1.0, a linear warm-up followed by cosine decay, and an exponential moving average at decay 0.999. Recordings carrying the alternating rhythm labels are oversampled so that those classes appear in each batch, and the module holds 1.8M parameters. For both priors the schedule length and batch size are set per corpus.

All training runs and evaluations seed the random-number generators from a single integer, and the three networks are trained once at seed 0. All experiments run on a single workstation with three NVIDIA RTX PRO 5000 Blackwell GPUs of 51 GB each, under Ubuntu 24.04 LTS with Linux kernel 6.17, and each of the three networks is trained on one GPU. Code runs on Python 3.12.13 and PyTorch 2.11.0 with CUDA 12.8, using NumPy 2.4.4, SciPy 1.18.0, scikit-learn 1.9.0, and NeuroKit2 0.2.13 for the R-peak detector used identically across all generators and evaluations.

## Evaluation Protocol Details

**Train-on-synthetic scoring.** Each train-on-synthetic score trains a diagnostic classifier from scratch on a generated corpus and evaluates it on the held-out real fold, so that the number reported for a generator reflects only what its samples teach a downstream model. The classifier, the preprocessing, and the label set are held fixed across all generators, and the same R-peak detector is used for all interval measurements. A classifier trained on real data provides the ceiling for each comparison, and all generators are trained to convergence before they are sampled. The aggregate scores reported in the paper average the downstream classifier over three seeds. The arrhythmia-detection transfer experiments, whose positive class is far smaller, report the mean and standard deviation over the seeds given in the caption of Table 3. Sampling from both priors is stochastic, so each generated corpus is drawn once and then held fixed across the seeds of the downstream classifier, which isolates the

variance of the evaluation from the variance of generation. Run-level comparisons use Welch's $t$-test, which does not assume equal variances and takes its degrees of freedom from the Welch–Satterthwaite approximation.

**The MIT-BIH transfer detector.** The detector evaluated on MIT-BIH is a small one-dimensional convolutional network over the interval series, trained from scratch for each seed.

**Cross-validated paired comparison.** Comparing our model against the backbone requires more care than comparing against an external generator, because the two differ in one component and their aggregate scores sit within a few thousandths of each other. We therefore partition the synthetic corpus into five folds and, for each fold, train the downstream classifier on the remaining four and evaluate on the same held-out real test set, which yields five paired measurements on identical splits. A paired $t$ test on $4$ degrees of freedom gives $t = -0.72$, $p = 0.51$, and a $95\%$ confidence interval of $[-0.0042, +0.0025]$ that contains zero. The interval also contains the $+0.0024$ difference visible in the aggregate table. We report the two as tied on this metric throughout, and our contribution lies in the dependence result instead.

**Robustness to the evaluation architecture.** We further evaluate all generators at $101$ layers rather than the $50$ used throughout, changing nothing else. The margin between our model and the strongest baseline is $0.070$ at this depth, against $0.072$ at $50$ layers, and the real-data ceiling differs by $0.0001$.

**Per-recording measurement.** The dependence statistic is computed per recording rather than pooled, since pooling intervals across recordings mixes rate differences into the autocorrelation and inflates it. For each recording we detect the R-peaks, form the interval sequence, discard intervals outside a physiologically admissible window, and compute (1). The per-recording values are then averaged within a diagnostic label. Recordings in which fewer than five admissible intervals survive detection are excluded, and the same exclusion applies to real and generated data. For the alternating-rhythm comparisons we restrict both real and generated data to the same label and match the number of recordings. Significance is assessed against a within-recording permutation null. For each recording we draw fifty random permutations of its own interval order and recompute the statistic, and the observed values are compared with the permuted ones by a one-sided Mann–Whitney test. Both the observed and the permuted statistic are summarised by their median across recordings.

## Train-on-Synthetic Results

We report the full train-on-synthetic comparison on PTB-XL in the paper, and state the value reached on CinC 2020 in prose. Table 1 gives the complete comparison on CinC 2020 and on MIMIC-IV-ECG, against the same roster of baselines, though the MIMIC-IV-ECG classifier is fit over $34$ diagnostic labels.

The proposed method leads all external baselines on CinC 2020, and on MIMIC-IV-ECG it remains ahead of the strongest external baseline, WaveStitch, though by a narrower margin than on the other two corpora. A masked autoregressive backbone has no notion of the copula, so this table is a property of the shared morphology model rather than of the dependence mechanism we propose.

| Model | CinC 2020 | MIMIC-IV-ECG |
| --- | --- | --- |
| Real data (ceiling) | 0.9341 | 0.9562 |
| **Ours** | 0.9046 | 0.8299 |
| WaveStitch | 0.8313 | 0.8135 |
| VerbalTS | 0.7253 | 0.4926 |
| TEdit | 0.6000 | 0.6652 |
| TimeVQVAE | 0.4848 | 0.6680 |
| SSSD-ECG | 0.7367 | 0.7517 |
| DCGAN | 0.5437 | 0.5008 |
| MultiODE-GAN | 0.5523 | 0.5428 |
| WaveGAN | 0.5635 | 0.5292 |
| Bridge | 0.4947 | 0.4922 |

Table 1: CinC 2020 and MIMIC-IV-ECG diagnostic quality as train-on-synthetic macro-AUC.


\end{document}